\documentclass[10pt,twocolumn,letterpaper]{article}

\usepackage{cvpr}              % To produce the CAMERA-READY version
\usepackage{booktabs}
\usepackage{multirow}
\usepackage[table]{xcolor}
\usepackage[utf8]{inputenc}
\usepackage{bm}
\usepackage{cuted} %< for strip environment

\usepackage{currfile} %< for \currfilebase macro

\usepackage{caption} %< for "\captionof" commands (teaser)
\usepackage[theorems]{tcolorbox}
\usepackage{cuted}
\definecolor{cvprblue}{rgb}{0.21,0.49,0.74}
\usepackage[table]{xcolor}
\newcommand{\allthree}[1]{\cellcolor{blue!9}#1}
\newcommand{\first}[1]{\textbf{\uline{#1}}}
\newcommand{\second}[1]{\uline{#1}}
\usepackage{xcolor}
\definecolor{posred}{HTML}{C74A4A}
\definecolor{negblue}{HTML}{367BB5}
\usepackage{tabularx}
\usepackage{array}

\usepackage[normalem]{ulem}
\usepackage[table]{xcolor}
\usepackage{graphicx}

\definecolor{posbg}{RGB}{255,235,232}
\definecolor{negbg}{RGB}{231,241,252}

\newcommand{\poscell}[1]{\cellcolor{posbg}+#1}
\newcommand{\negcell}[1]{\cellcolor{negbg}$-$#1}
\usepackage[pagebackref,breaklinks,colorlinks,allcolors=cvprblue]{hyperref}
\def\confName{CVPR}
\def\confYear{2027}

\title{GROW: A Diagnostic Egocentric VideoQA Benchmark \\
for Orchard Decision Reasoning\vspace{-15pt}}

\author{
Risa Shinoda$^{1}$ \hspace{7pt}
Wei Guo$^{1}$ \hspace{7pt}
Masashi Hatano$^{1}$ \hspace{7pt}
Kuniaki Saito$^{2}$ \\
Siyao Chen$^{1}$ \hspace{7pt}
Nakamasa Inoue$^{3}$ \hspace{7pt}
Fumio Okura$^{4}$ \hspace{7pt}
Yoichi Sato$^{1}$ \\
{\small
$^{1}$The University of Tokyo \quad
$^{2}$OMRON SINIC X Corporation \quad
$^{3}$Institute of Science Tokyo \quad
$^{4}$The University of Osaka
}
\vspace{-8pt}
}
\begin{document}
\maketitle
\begin{strip}\centering
\vspace{-0.5in}
\includegraphics[width=\textwidth]{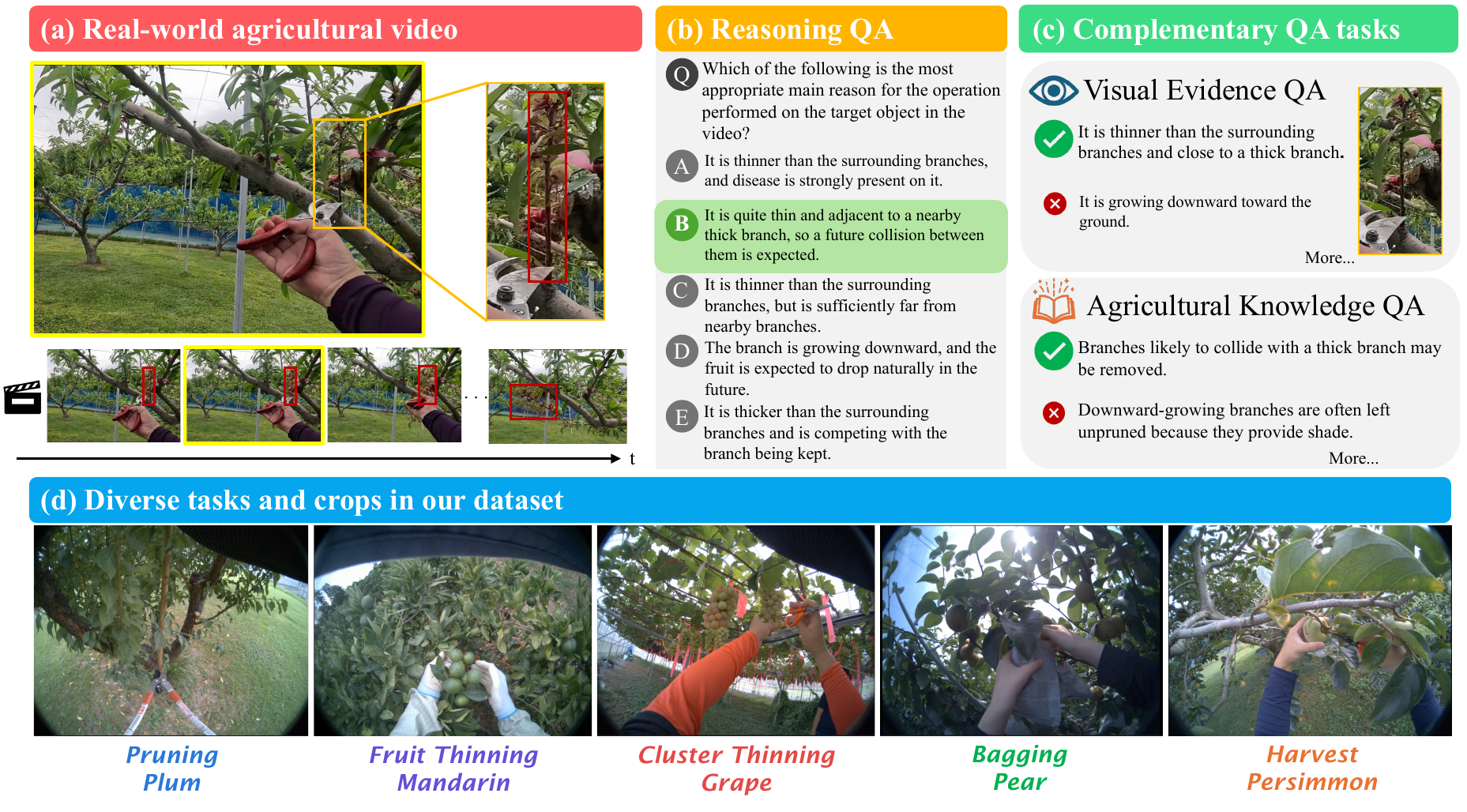}
 \vspace{-.3in}
\captionof{figure}{
\textbf{Overview of GROW.}
(a) Real-world egocentric agricultural video
with target object annotations.
(b) Reasoning QA evaluates the rationale behind an agricultural decision.
(c) Complementary Visual Evidence and Agricultural Knowledge QA assess the underlying observation and knowledge.
(d) Examples of diverse agricultural operations and crops in GROW. To our knowledge, GROW is the first agricultural video QA dataset, enabling analysis of VLM ability to analyze farmers' reasoning from an egocentric view.
}
\end{strip}

\vspace{-6pt}
\begin{abstract}
Agricultural decision making requires workers to combine
fine-grained visual observations with specialized cultivation
knowledge.
Understanding the reasoning behind such decisions is
essential for developing intelligent agricultural systems,
yet remains largely unexplored in real-world agricultural
operations.
In this work, we introduce \textbf{GROW} (\textbf{G}rounded
\textbf{R}easoning in \textbf{O}rchard \textbf{W}ork),
a diagnostic egocentric VideoQA benchmark for understanding
agricultural decisions in real-world orchard operations and, to our knowledge, the first agricultural video QA dataset.
Our dataset comprises three question types: Reasoning QA, Visual Evidence QA, and Agricultural Knowledge QA, enabling us to identify which aspects of agricultural decision understanding VLMs struggle with.
To construct this benchmark, we collect approximately 10 hours of egocentric video covering 8 crops and 17 agricultural operations, totaling 30 crop–operation combinations together with complementary external viewpoints and expert explanations of the decisions made during fieldwork.
Experiments with diverse VLMs reveal substantial gaps
between agricultural knowledge and decision-level reasoning.
Our diagnostic analyses further suggest that visual
understanding remains an important bottleneck, highlighting
the need to improve the perception of fine-grained visual
evidence in real-world agricultural environments.
We hope this benchmark will facilitate future research
on egocentric understanding and intelligent assistance
for agricultural work.
The project page is available at:
{\small\urlstyle{same}\url{https://dahlian00.github.io/GROWPage/}}
\looseness=-1
\vspace{-12pt}
\end{abstract}  
\section{Introduction}
\label{sec:introduction}

Agricultural work involves numerous decisions that require
workers to combine visual observations with specialized
cultivation knowledge.
While some decisions, such as removing visibly diseased
plant organs, are relatively straightforward, others
require subtle, context-dependent judgments.
For example, during fruit thinning, workers select fruits
to remove based on their size, position, and surrounding
growth conditions, while pruning requires assessing the
orientation and spatial relationships of branches.
Understanding such decisions requires more than recognizing
the performed action: it requires identifying relevant
visual evidence and applying agricultural knowledge
to the observed situation.
This ability is essential for developing intelligent
systems that can assist agricultural workers.

Egocentric videos offer a way to study such decisions by capturing the visual information available to workers as they perform tasks. Recent advances in egocentric vision have enabled substantial progress in understanding human activities from the perspective of the person performing them.
Large-scale datasets~\cite{Damen2022RESCALING,grauman2022ego4d,sener2022assembly101}
have advanced research on fine-grained action recognition,
object manipulation, and procedural activity understanding.
Beyond recognizing actions, VQA benchmarks~\cite{mangalam2023egoschema,cheng2024egothink,perrett2025hd}
have investigated egocentric video question answering,
fine-grained visual understanding, and reasoning.
These developments have established egocentric video
as an important resource for studying human activities
and evaluating how vision-language models (VLMs)
interpret complex real-world observations.

Recent agricultural benchmarks~\cite{shinoda2025agrobench,gauba2025agmmu}
have made important contributions to advancing
agricultural visual understanding through
image-based question-answering tasks.
However, two gaps remain: (i) existing agricultural VQA datasets are built from single images, so no video-based agricultural VQA dataset exists; and 
(ii) no egocentric video dataset is dedicated to expert farmers' operations and decisions.

To address these gaps, we introduce
\textbf{GROW}, an egocentric VideoQA benchmark for understanding
real-world agricultural decision-making.
Each decision is paired with Reasoning (R), Visual Evidence (VE), and Agricultural Knowledge (AK) questions, reflecting how farmers decide: they observe crops and their surroundings and apply their knowledge. This design allows us to analyze which of these aspects VLMs fail at.

To build GROW, we captured, to our knowledge, the first agriculture-specific egocentric dataset, covering a variety of orchard management operations involving fruits, branches, shoots, flowers, and other plant organs. Importantly, we collected not only the visual
observations but also explanations from experienced agricultural workers about the criteria underlying individual decisions during fieldwork, which form the basis of our reasoning annotations.

Our contributions are summarized as follows:
\begin{itemize}
    \item We introduce GROW, a diagnostic egocentric VideoQA benchmark comprising 2,031 question-answer pairs across 677 agricultural decision cases. By associating Reasoning, Visual Evidence, and Agricultural Knowledge questions with each decision, our benchmark enables separate evaluation of the capabilities required to understand agricultural decision-making.
    
    \item We collect an egocentric video dataset of real-world orchard operations covering 8 crops, 17 agricultural operations, and 30 crop–operation combinations, comprising approximately 10 hours of egocentric footage and 35.6 camera-hours across first-person and additional viewpoints.

    \item We systematically evaluate a diverse set of
    VLMs and conduct diagnostic analyses of visual
    information, target localization, and agricultural
    knowledge, revealing the challenges of applying
    domain knowledge to decisions observed during
    real-world agricultural work.
\end{itemize}

\section{Related Work}
\subsection{Egocentric Video Datasets and Benchmarks}
% Egocentric Datasets
Egocentric videos have been collected for a wide range of activities that require human knowledge and judgment.
Beyond everyday domains such as cooking~\cite{Damen2018EPICKITCHENS, Damen2021PAMI, Damen2022RESCALING, NEURIPS2024_f4a04396} and assembly~\cite{sener2022assembly101, ragusa2023meccano}, recent datasets have expanded to specialized domains where data collection is inherently difficult, including industrial settings~\cite{schoonbeek2024industreal, ragusa2024enigma, ragusa2026enigma}, surgery~\cite{fujii2024egosurgery}, and life science experiments~\cite{yagi2025finebio}.
Another line of work focuses on capturing expert skill or knowledge: ego-exo recordings with expert commentary~\cite{grauman2024ego}, demonstration following~\cite{huang2024egoexolearn}, or expert-trainee dialogues~\cite{ragusa2026ego, sakai2025egoinstruct, wang2023holoassist}.

% Egocentric VQA
Building on these datasets, numerous egocentric VQA benchmarks evaluate VLMs on long-form understanding~\cite{mangalam2023egoschema, chandrasegaran2024hourvideo}, task reasoning and planning~\cite{jia2022egotaskqa, chen2026egoplan, qiu2026egoplan}, first-person thinking~\cite{cheng2024egothink}, and fine-grained understanding~\cite{perrett2025hd}.
However, these benchmarks mainly focus on daily-life activities.
EgoCross~\cite{li2026egocross} extends evaluation to scarce domains, yet its questions do not focus on expert decision-making.

% Gap in Agriculture
Agriculture remains largely absent from this progress.
Although Ego4D~\cite{grauman2022ego4d} contains gardening- and farming-related scenarios, their number is limited and rarely captures experts making explicit operational decisions.
To our knowledge, we present the first egocentric video recordings of expert orchard operations, paired with QA that diagnoses whether VLMs' failures stem from seeing, knowing, or reasoning.
Beyond evaluation, our dataset may also facilitate future work on robot learning from human demonstrations~\cite{punamiya2026egoverse, kareer2025egomimic, hoque2026egodex, liu2025egozero, kurihara2026egoreveal} or novice assistance~\cite{wang2023holoassist, ragusa2026ego, ashutosh2025expertaf}.

\subsection{Vision-Language Understanding in Agriculture}

\begin{table}[t]
\centering
\caption{\textbf{Comparison of agricultural VLM benchmarks.}
GROW evaluates the rationale behind observed agricultural
operations through egocentric video and decomposed QA.}
\label{tab:benchmark_comparison}
\scriptsize
\setlength{\tabcolsep}{2.5pt}
\renewcommand{\arraystretch}{1.15}
\begin{tabularx}{\columnwidth}{
@{} l c >{\raggedright\arraybackslash}X c c @{}
}
\toprule
Benchmark & Input & QA Target &
\shortstack{Work\\Video} &
\shortstack{Decomposed\\QA} \\
\midrule
AgroBench~\cite{shinoda2025agrobench}
& Image & Identification \& management & -- & -- \\
AgMMU~\cite{gauba2025agmmu}
& Image & Diagnosis \& management & -- & -- \\
MIRAGE~\cite{dongre2025mirage}
& Image & Consultation decisions & -- & -- \\
AgroCoT~\cite{wen2025agrocot}
& Image & Visual analysis \& management & -- & -- \\
\rowcolor{cyan!12}
\textbf{GROW (Ours)}
& \textbf{Video}
& \textbf{Operation rationale}
& \checkmark & \checkmark \\
\bottomrule
\end{tabularx}
\end{table}

Recent advances in vision-language models (VLMs) have motivated agricultural benchmarks covering diverse tasks, including crop disease diagnosis, plant stress phenotyping, and crop management~\cite{shinoda2025agrobench, arshad2025leveraging, liu2024multimodal, sakib2025plantexpertvqa}. Other benchmarks investigate agricultural knowledge and decision-making through real-world grower--expert consultations~\cite{gauba2025agmmu, dongre2025mirage} and agricultural question answering~\cite{kpodo2024agxqa, zhang2024empowering}. AgroMind~\cite{li2025agromind} and AgroOmni~\cite{zhang2026agroomni} further extend agricultural understanding to remote sensing and multi-view imagery.

Recent studies have also explored more complex agricultural reasoning. Agri-CM$^3$~\cite{wang2025agricm3} evaluates multi-level reasoning for agricultural management, while AgReason~\cite{zaremehrjerdi2025largereasoningmodelsagriculture} and AgroCoT~\cite{wen2025agrocot} investigate open-ended reasoning and chain-of-thought explanations, respectively. MIRAGE~\cite{dongre2025mirage} additionally examines information-seeking and decision-making in real-world agricultural consultations.

As summarized in Table~\ref{tab:benchmark_comparison},
existing agricultural benchmarks primarily focus on
identification, diagnosis, management, or expert consultation.
In contrast, GROW evaluates the reasoning behind specific
decisions made during real-world orchard operations through
egocentric video. By separately assessing visual evidence,
agricultural knowledge, and reasoning, GROW enables a more
diagnostic evaluation of agricultural decision understanding.

\section{Benchmark Construction}
\label{sec:benchmark}

We construct the \textbf{GROW} dataset to evaluate whether vision-language
models can understand the reasoning behind real-world agricultural
operations.
Our benchmark is built from egocentric videos collected during actual
agricultural work. 
We focus on decisions involving specific target plant
organs, such as fruits, branches, shoots, or flowers,
that workers select for manipulation or treatment.
Each decision case captures the reasoning behind
an operation performed on the selected target.

\begin{figure}[t]
    \centering
    \includegraphics[width=1.0\linewidth]{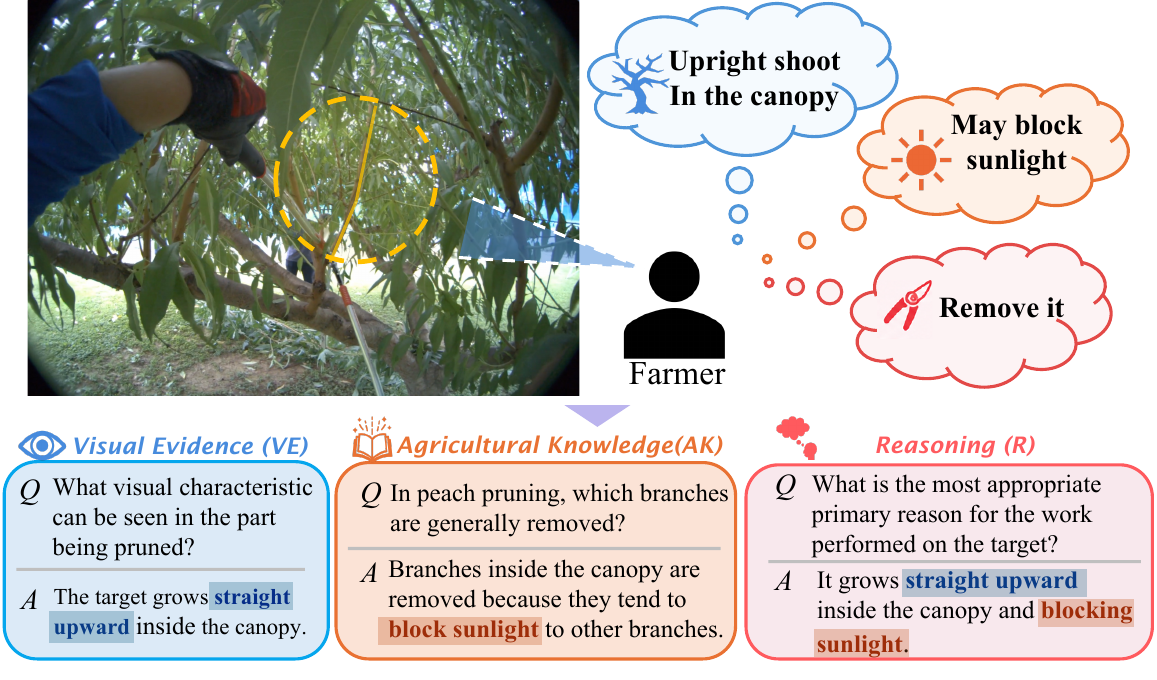}
\caption{
\textbf{Three QA Tasks in GROW.}
Farmers make decisions by combining visual observations and agricultural knowledge.
GROW evaluates these abilities through Visual Evidence, Agricultural Knowledge, and Reasoning QA.
}
    \label{fig:task_define}
\end{figure}

\subsection{GROW Benchmark Tasks}
\label{sec:benchmark_tasks}

Agricultural decision-making requires more than recognizing
objects or actions. Farmers must observe the visual
characteristics of crops, such as their size, color, and
spatial relationships, and interpret these observations
using agricultural knowledge to determine appropriate
actions.

Motivated by this process, we define three complementary
question-answering tasks, as illustrated in
Fig.~\ref{fig:task_define}:
\textbf{Reasoning (R)},
\textbf{Visual Evidence (VE)}, and
\textbf{Agricultural Knowledge (AK)}.
R evaluates whether the model can integrate visual
evidence and agricultural knowledge to explain
why a particular action is performed.
VE evaluates whether a model can identify relevant
visual observations from the video, while AK assesses
its understanding of the agricultural principles
underlying the operation.

Reasoning accuracy alone does not reveal whether a model reaches the correct answer through visual understanding, agricultural knowledge, or answer preferences. Evaluating VE, AK, and R separately for the same decision enables a finer-grained analysis of failure modes.

\begin{figure*}[t]
    \centering
    \includegraphics[width=1.0\linewidth]{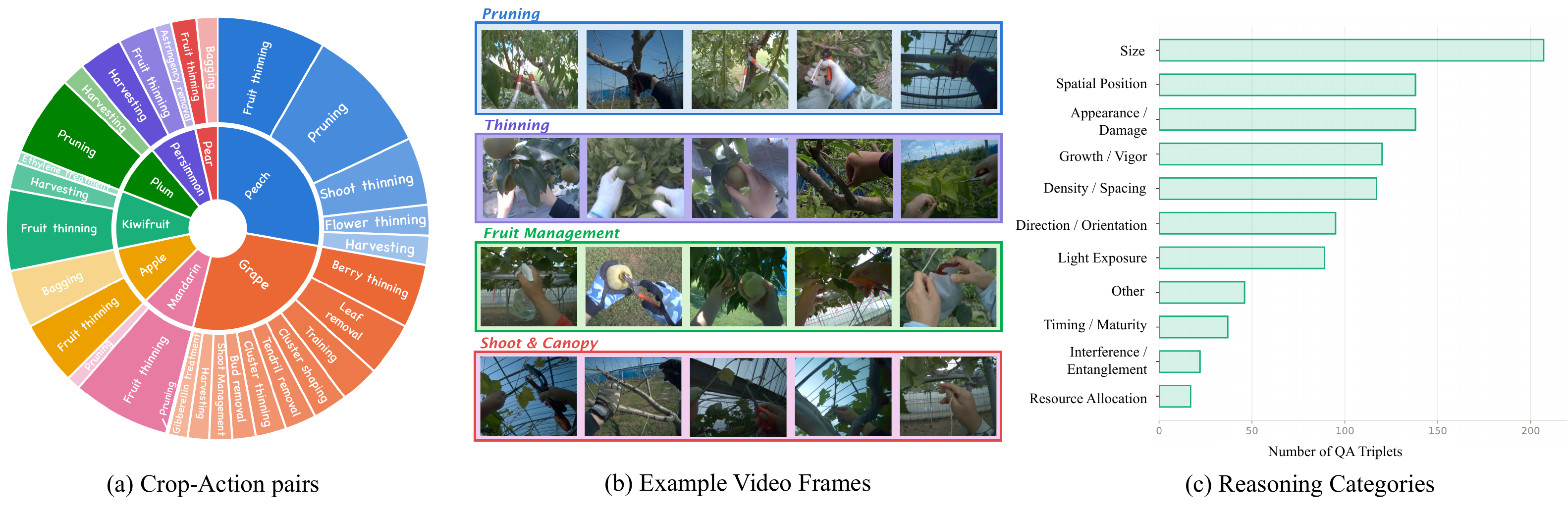}
\caption{
\textbf{Overview of the GROW dataset.}
(a) Distribution of crop--action pairs across different crops and agricultural operations.
(b) Representative video frames from the four agricultural operation groups: Pruning, Thinning, Fruit Management, and Shoot \& Canopy.
(c) Distribution of reasoning categories, illustrating the diverse visual and agricultural factors involved in orchard decision making.
}
    
    \label{fig:piechart}
\end{figure*}
\subsection{Data Collection}
\label{sec:dataset_collection}
\noindent\textbf{Recording Sites and Agricultural Experts.}
We collected videos of agricultural operations at four
sites, including an experimental farm
operated by a university and three commercial farms.
The recordings cover eight crops and 17 agricultural operations, comprising 30 crop–operation combinations.
The recording sites employ Asian- and European-style
orchard training and cultivation systems, providing
diversity in cultivation practices and orchard structures.
Most operations were performed by experienced agricultural
workers, with five experts participating in the recordings.

\noindent\textbf{Camera Setup.}
We recorded agricultural operations primarily using
first-person wearable cameras (Project Aria Device~\cite{engel2023project}), capturing the worker's viewpoint throughout
each operation.
The egocentric recordings have resolutions ranging from
$1408 \times 1408$ to $2016 \times 1512$ pixels,
with frame rates of 30 or 60 fps.
To complement the primary egocentric recordings,
we also collected videos using chest-mounted cameras
and fixed external cameras, capturing the same operations
from additional viewpoints.

\noindent\textbf{Knowledge Extraction.}
During fieldwork, the authors directly observed agricultural operations and asked experienced workers to explain the criteria underlying their decisions. Whenever the reasoning behind a particular operation was unclear, the authors sought clarification from the workers on site. The authors also performed agricultural tasks under expert guidance to better understand the decision-making process and identify gaps in their own understanding. Any remaining uncertainties were discussed with the experts to clarify the relevant visual observations and cultivation knowledge.

\subsection{QA Annotation}

\noindent\textbf{Reasoning Annotations.}
We first annotate target objects with bounding boxes over the duration of each agricultural operation. Although some bounding box annotations were outsourced to a professional annotation company, reasoning annotations were conducted by the authors who participated in the field recordings, drawing on explanations obtained directly from agricultural experts. We prioritized cases where the workers' explanations were available in the recorded audio, allowing the underlying decision criteria to be identified with confidence. Cases with unclear reasoning or insufficient visual evidence were excluded from QA construction. Of the 2,786 annotated object tracks, 715 (25.7\%) were selected for the final 677 decision cases, as some decisions involve multiple target objects. This conservative selection reduces ambiguity while retaining diverse agricultural operations and reasoning categories.

\noindent\textbf{Visual Evidence and Agricultural Knowledge Annotations.}
Following the reasoning annotations, the authors who participated in the field recordings annotated the corresponding visual evidence and agricultural knowledge based on the identified reasoning.
For visual evidence annotations, we carefully reviewed each annotated video clip and verified that the relevant visual characteristics were observable in the footage.
For agricultural knowledge annotations, we used
the expert knowledge obtained during fieldwork,
while also verifying that the knowledge was not
specific to the recording site but applicable
to orchard cultivation more generally.

\noindent\textbf{QA Annotations.}
Based on the reasoning, visual evidence, and agricultural
knowledge annotations, we construct three types of
five-choice questions for each agricultural decision.
Each question consists of one correct answer and four
distractors.
For Reasoning QA, the questions ask why a particular
operation was performed on the target object.
Visual Evidence QA focuses on the observable
characteristics of the target, while Agricultural
Knowledge QA assesses general cultivation knowledge
without requiring visual observations.
We carefully design the distractors to be plausible
while ensuring that they do not constitute alternative
correct answers to the corresponding questions.
All questions and answer choices are reviewed and
refined by the authors to reduce ambiguity and ensure
consistency with the original annotations.
\begin{table*}[t]
\centering
\caption{
\textbf{Model performance across agricultural operation categories.}
R, VE, and AK denote Reasoning, Visual Evidence, and
Agricultural Knowledge QA, respectively.
ALL3 denotes the percentage of samples for which all
three questions are answered correctly.
The best results are highlighted in bold and underlined,
while the second-best results are underlined.
}
\label{tab:overall}
\setlength{\tabcolsep}{3pt}
\renewcommand{\arraystretch}{1.1}
\resizebox{\textwidth}{!}{
\begin{tabular}{l*{20}{c}}
\toprule
\multirow{2}{*}{Model}
& \multicolumn{4}{c}{Pruning}
& \multicolumn{4}{c}{Thinning}
& \multicolumn{4}{c}{Fruit Management}
& \multicolumn{4}{c}{Shoot \& Canopy}
& \multicolumn{4}{c}{Overall} \\
\cmidrule(lr){2-5}
\cmidrule(lr){6-9}
\cmidrule(lr){10-13}
\cmidrule(lr){14-17}
\cmidrule(l){18-21}
& R & VE & AK & \allthree{ALL3}
& R & VE & AK & \allthree{ALL3}
& R & VE & AK & \allthree{ALL3}
& R & VE & AK & \allthree{ALL3}
& R & VE & AK & \allthree{ALL3} \\
\midrule

\multicolumn{21}{l}{\textit{Closed-source Models}} \\

GPT-5-mini
& 56.0 & 44.0 & 90.5 & \allthree{21.6}
& 57.4 & 48.7 & 75.2 & \allthree{30.0}
& 72.6 & 72.6 & 82.7 & \allthree{50.0}
& 48.8 & \second{74.0} & 72.4 & \allthree{24.4}
& 60.3 & 59.8 & 79.6 & \allthree{33.7} \\

GPT-6-Luna
& 44.8 & 50.9 & \second{94.8} & \allthree{27.6}
& \second{65.2} & \second{55.2} & \second{88.3}
& \allthree{\second{36.1}}
& \second{80.8} & 80.8 & 92.3
& \allthree{\second{64.9}}
& \second{56.1} & 66.7 & 74.8
& \allthree{30.9}
& \second{64.8} & 64.4 & \second{88.2}
& \allthree{\second{42.5}} \\

Gemini-3.5-flash-lite
& 50.0 & 50.0 & \first{95.7} & \allthree{25.9}
& 49.6 & 51.3 & 84.3 & \allthree{27.8}
& 76.4 & 78.8 & \second{93.8} & \allthree{63.0}
& 55.3 & 69.9 & 70.7 & \allthree{29.3}
& 58.9 & 62.9 & 86.7 & \allthree{38.6} \\

Gemini-4-Carbon
& \first{67.2} & \first{72.4} & 88.8
& \allthree{\first{50.0}}
& \first{82.6} & \first{78.7} & \first{91.3}
& \allthree{\first{67.4}}
& \first{88.0} & \first{88.5} & \first{94.7}
& \allthree{\first{76.0}}
& \first{73.2} & 72.4 & \first{85.4}
& \allthree{\first{50.4}}
& \first{79.9} & \first{79.5} & \first{90.8}
& \allthree{\first{64.0}} \\

\midrule
\multicolumn{21}{l}{\textit{Open-weight Models}} \\

Qwen3.5-9B
& 40.5 & 48.3 & 87.9 & \allthree{20.7}
& 38.3 & 51.3 & 69.1 & \allthree{17.4}
& 67.3 & 74.0 & 84.1 & \allthree{45.7}
& 35.8 & 66.7 & 67.5 & \allthree{15.4}
& 47.1 & 60.6 & 76.7 & \allthree{26.3} \\

Qwen3.5-27B
& 39.7 & 53.4 & \second{94.8} & \allthree{24.1}
& 45.7 & 51.3 & 79.1 & \allthree{22.2}
& 76.0 & \second{83.7} & 90.4 & \allthree{63.9}
& 53.7 & \second{74.0} & \second{79.7}
& \allthree{\second{39.0}}
& 55.4 & \second{65.7} & 85.4 & \allthree{38.4} \\

InternVL3.5-8B
& 47.4 & 27.6 & 87.9 & \allthree{14.7}
& 31.7 & 48.7 & 75.2 & \allthree{13.5}
& 59.1 & 64.9 & 87.5 & \allthree{37.0}
& 26.8 & 48.0 & 52.8 & \allthree{4.9}
& 41.9 & 49.9 & 77.1 & \allthree{19.4} \\

InternVL3.5-38B
& \second{63.8} & 42.2 & 93.1
& \allthree{\second{29.3}}
& 36.1 & 54.8 & 74.8 & \allthree{20.4}
& 61.1 & 76.0 & 90.9 & \allthree{45.2}
& 47.2 & 64.2 & 70.7 & \allthree{22.8}
& 50.5 & 60.9 & 82.1 & \allthree{30.0} \\

Gemma4-31B-it
& 47.4 & \second{55.2} & 94.0 & \allthree{22.4}
& 43.9 & 50.9 & 80.4 & \allthree{23.9}
& 76.4 & 72.1 & 88.5 & \allthree{53.4}
& 48.8 & \first{76.4} & 76.4 & \allthree{28.5}
& 55.4 & 62.8 & 84.5 & \allthree{33.5} \\

LLaVA-NeXT-Video-7B
& 21.6 & 27.6 & 49.1 & \allthree{1.7}
& 27.0 & 28.7 & 48.7 & \allthree{7.0}
& 39.9 & 37.5 & 65.9 & \allthree{14.4}
& 34.1 & 37.4 & 58.5 & \allthree{6.5}
& 31.3 & 32.8 & 55.8 & \allthree{8.3} \\

\bottomrule
\end{tabular}
}

\end{table*}
\subsection{Dataset Statistics}
\label{sec:dataset_statistics}

\noindent\textbf{Video Statistics.}
GROW comprises approximately 35.6 camera-hours of video recorded across 21 sessions at four agricultural sites. The recordings include around 10 hours of primary egocentric video captured using Project Aria, together with additional footage from external viewpoints. 
% The dataset covers eight crops and 20 agricultural operations, resulting in 34 crop–operation combinations. 
These recordings capture diverse orchard operations, including pruning, thinning, harvesting, and canopy management, under different cultivation practices and orchard structures.
As shown in Fig.~\ref{fig:piechart}, the recordings encompass both crop-specific practices and operations shared across multiple crops.

\noindent\textbf{QA Statistics.}
We construct 2,031 five-choice question-answer pairs
covering 677 agricultural decisions.
The questions comprise three complementary types:
Reasoning (R), Visual Evidence (VE), and
Agricultural Knowledge (AK).
They span four major operation categories:
Pruning, Thinning, Fruit Management, and
Shoot \& Canopy.
Each question consists of one correct answer and
four distractors.
The dataset includes operations of varying temporal
durations, from brief pruning actions to longer
cluster shaping and bagging operations.
The reasoning annotations cover diverse decision
criteria, including fruit size, spacing, growth,
appearance, and spatial position.

\section{Experiments}
\label{sec:experiments}

We use our benchmark to investigate three questions:
(1) how well current VLMs understand agricultural decisions,
(2) whether their failures originate from visual perception,
agricultural knowledge, or their integration, and
(3) whether explicitly providing relevant agricultural knowledge
improves their reasoning.

\subsection{Experimental Setup}

\noindent\textbf{Models.}
We evaluate ten vision-language models, including four
closed-source models (GPT-5-mini~\cite{singh2025openai}, GPT-6-Luna~\cite{openai2026gpt6},
Gemini-3.5-flash-lite~\cite{google2026gemini35flashlite}, and Gemini-4-Carbon~\cite{google_deepmind_gemini4carbon_2026}) and six open-weight models
(Qwen3.5-9B~\cite{qwen3.5}, Qwen3.5-27B~\cite{qwen3.5}, InternVL3.5-8B~\cite{wang2025internvl3_5},
InternVL3.5-38B~\cite{wang2025internvl3_5}, Gemma4-31B-it~\cite{gemmateam2026gemma4}, and LLaVA-NeXT-Video-7B~\cite{zhang2024llavanext-video}).
All models are evaluated in a zero-shot setting.

\noindent\textbf{Evaluation protocol.}
Each agricultural decision is associated with three
five-choice questions: Reasoning (R), Visual Evidence (VE),
and Agricultural Knowledge (AK).
For R and VE, models receive the corresponding video
frames, question, and five answer choices.
For AK, models receive only the question and answer choices,
without visual input.
We report multiple-choice accuracy for each task separately.
We additionally report ALL3, the percentage of decision
cases for which all three questions (R, VE, and AK)
are answered correctly.

\noindent\textbf{Implementation details.}
We uniformly sample eight frames from each video clip,
ensuring that the annotated highlight interval is represented
when required by the question.
The same question content and answer choices are used
across models.
Additional implementation details are provided in the
supplementary material.

\subsection{Overall Performance}
\label{sec:overall_results}
We first evaluate model performance on Reasoning (R),
Visual Evidence (VE), and Agricultural Knowledge (AK)
questions. As shown in Table~\ref{tab:overall},
models generally achieve higher accuracy on AK than
on R and VE, indicating that agricultural knowledge
alone is insufficient to explain decisions observed
in real-world operations.

Among the evaluated models, Gemini-4-Carbon achieves
the highest overall performance, with accuracies of
79.9\% on R, 79.5\% on VE, and 90.8\% on AK.
However, even this model exhibits a considerable gap
between knowledge and visually grounded reasoning.
Other models show larger discrepancies.
For example, Gemma4-31B-it achieves 84.5\% on AK,
but only 55.4\% on R and 62.8\% on VE.
Furthermore, the ALL3 results indicate that
correctly answering all three questions for the
same decision remains challenging, highlighting
the value of evaluating these components jointly.
% We further investigate these differences across crops
% and agricultural operations in the following section.

\subsection{Performance across Reasoning Categories}
\label{sec:crop_action}
\begin{figure}[t]
    \centering
    \includegraphics[width=\columnwidth]{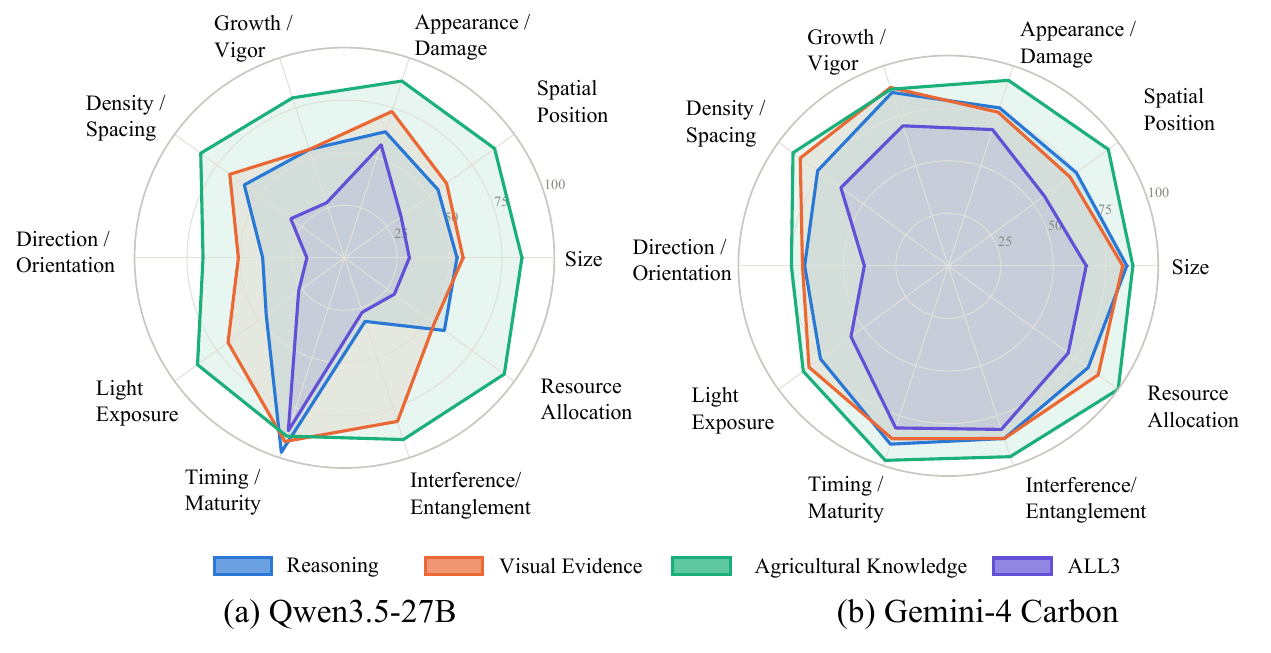}
    \caption{\textbf{Performance across agricultural reasoning categories.}
    Accuracy (\%) on Reasoning (R), Visual Evidence (VE),
    and Agricultural Knowledge (AK) questions, together with ALL3, across different reasoning categories for (a) Qwen3.5-27B and (b) Gemini-4-Carbon.}
    \label{fig:reasoning_categories}

\end{figure}
Fig.~\ref{fig:reasoning_categories} breaks down
performance by reasoning category. The trend
observed in Sec.~~\ref{sec:overall_results} generally persists:
AK accuracy exceeds R and VE in most categories
for both models. However, the models differ in
their category-wise performance patterns.
Gemini-4-Carbon performs relatively consistently
across categories, whereas Qwen3.5-27B shows
larger variations in R accuracy, performing poorly
on Direction / Orientation and Light Exposure
while achieving R accuracy comparable to
Gemini-4-Carbon on Timing / Maturity.

\subsection{Impact of Visual Input}
\begin{figure}[t]
    \centering
    \includegraphics[width=\columnwidth]{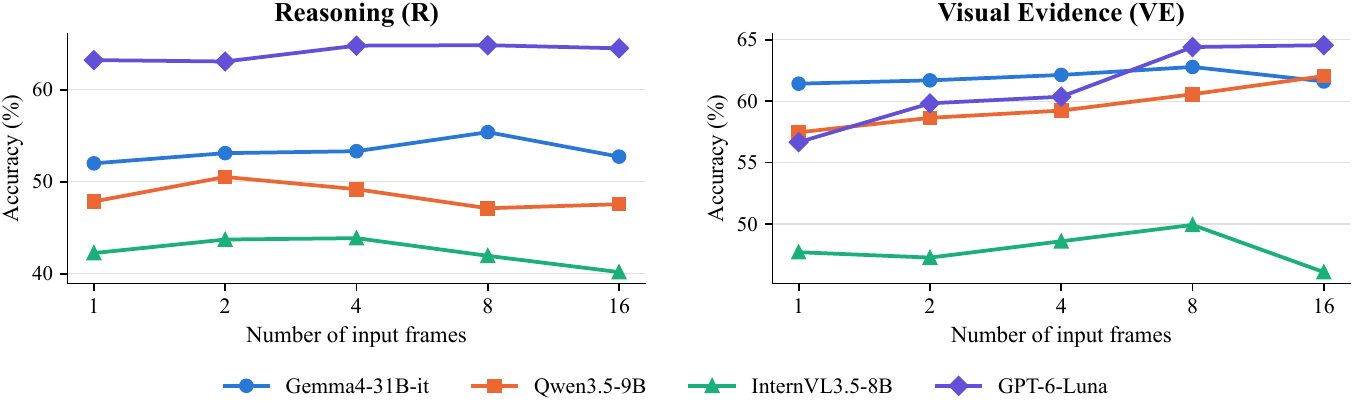}
\caption{\textbf{Impact of the number of input frames.}
Reasoning (R) and Visual Evidence (VE) accuracy (\%)
for four VLMs evaluated with 1, 2, 4, 8, and 16 input
frames per video. }
    \label{fig:frame_ablation}
\end{figure}

\noindent\textbf{Number of Input Frames.}
We vary the number of input frames from 1 to 16
while keeping the evaluation questions fixed.
As shown in Fig.~\ref{fig:frame_ablation},
more frames do not consistently improve performance.
Gemma4-31B-it and GPT-6-Luna achieve their highest
Reasoning accuracy with eight frames, whereas
Qwen3.5-9B and InternVL3.5-8B peak with only two to
four frames, and none performs best with 16 frames.
The effect also differs between tasks: the Visual
Evidence accuracy of Qwen3.5-9B increases steadily
up to 16 frames, although its Reasoning accuracy
peaks at two.
These results suggest that additional temporal
information can help models perceive visual evidence
without necessarily improving decision-level reasoning.

\label{sec:temporal_analysis}
\begin{figure}[t]
    \centering
    \includegraphics[width=\columnwidth]{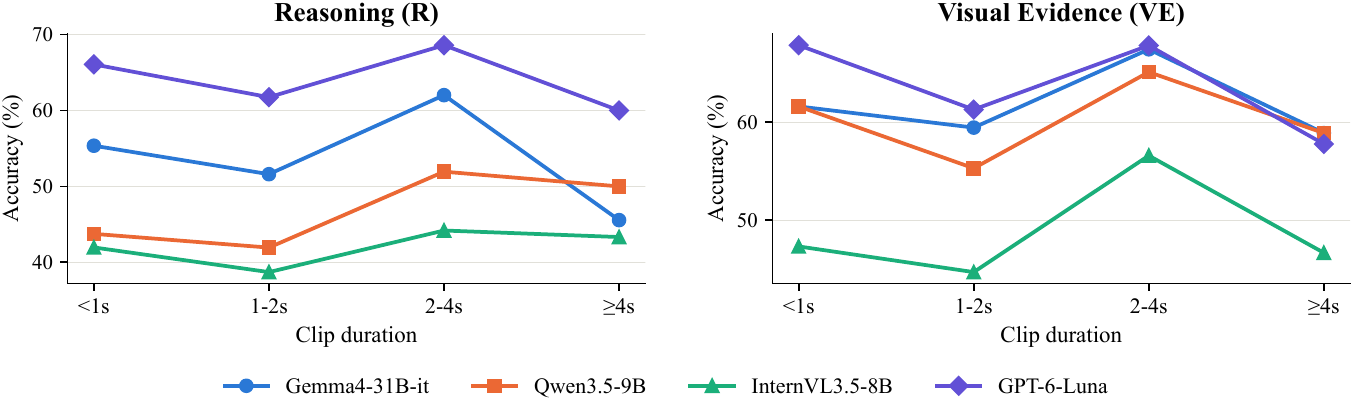}
\caption{\textbf{Performance across video durations.}
Reasoning (R) and Visual Evidence (VE) accuracy
of four VLMs across four clip duration ranges,
using eight input frames per video.}
    \label{fig:duration_ablation}
\end{figure}

\noindent\textbf{Input Video Duration.}
We further analyze model performance across four
video duration ranges: shorter than 1 second,
1--2 seconds, 2--4 seconds, and at least 4 seconds.
As shown in Fig.~\ref{fig:duration_ablation}, accuracy does not increase monotonically with video duration. All four models achieve their highest Reasoning accuracy on clips lasting 2–4 seconds, and accuracy drops for clips of at least 4 seconds. Longer clips thus do not consistently yield higher accuracy for either Reasoning or Visual Evidence QA.
These findings indicate that performance depends
on more than video duration alone, highlighting
the challenges of understanding fine-grained
agricultural decisions across different temporal scales.

\begin{figure*}[t]
    \centering
    \includegraphics[width=1.0\linewidth]{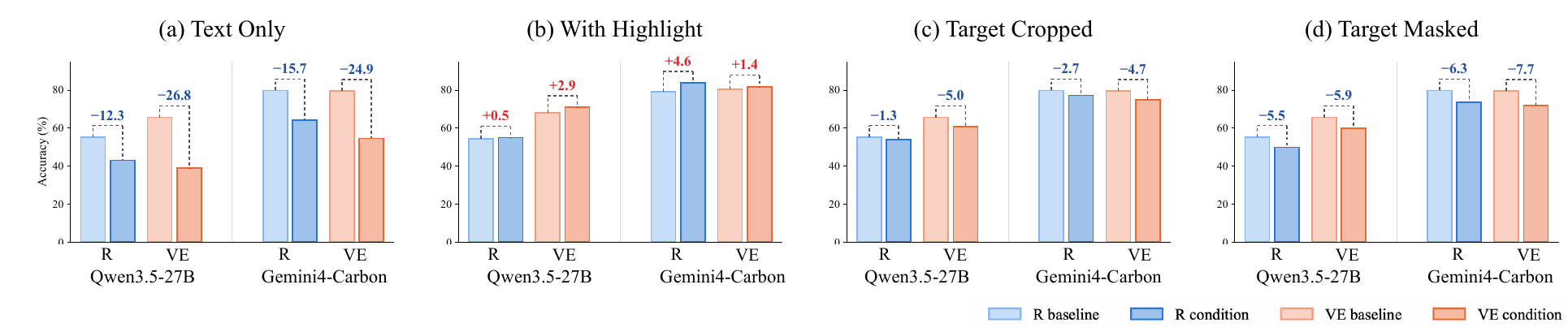}
\caption{\textbf{Impact of Visual Input.}
Reasoning (R) and Visual Evidence (VE) accuracy for Qwen3.5-27B and Gemini-4-Carbon under four visual input conditions: (a) Text Only, (b) With Highlight, (c) Target Cropped, and (d) Target Masked. Accuracy changes (pp) are relative to the corresponding eight-frame baseline.}
    \label{fig:ablation_visual}
\end{figure*}

\noindent\textbf{Visual Information and Target Localization.}
We investigate how visual information and target localization affect agricultural decision understanding. As shown in Fig.~\ref{fig:ablation_visual}, we evaluate four conditions: removing visual input (Text Only), highlighting the target with a bounding box (With Highlight), cropping the target region (Target Cropped), and masking the target region (Target Masked). All conditions are compared against the corresponding eight-frame baseline.

\noindent{\textbf{Impact of Removing Visual Input.}}
As shown in Fig.~\ref{fig:ablation_visual}(a), removing
visual input substantially reduces performance for
both models. Reasoning accuracy drops by 12.3 and
15.7 percentage points for Qwen3.5-27B and
Gemini-4-Carbon, respectively, while Visual Evidence
accuracy decreases by 26.8 and 24.9 points.
The substantial drop in VE highlights the difficulty of
identifying visual evidence without access to the video.
Without visual input, models may favor options
describing situations that commonly occur in
agricultural practice, rather than those
corresponding to the actual scene.

\label{sec:diagnostic}

\noindent{\textbf{Impact of Target Localization.}}
As shown in Fig.~\ref{fig:ablation_visual}(b), explicitly
highlighting the target yields modest improvements
in R and VE, ranging from 0.5 to 4.6 percentage points.
In contrast, cropping the target region
(Fig.~\ref{fig:ablation_visual}(c)) reduces accuracy
by 1.3--5.0 points, suggesting the importance of
surrounding visual context.
Masking the target (Fig.~\ref{fig:ablation_visual}(d))
leads to further degradation, with decreases of
5.5--7.7 points.
Together, these results suggest that both the target
object and its surrounding context contribute to
agricultural decision understanding, while explicit
target localization provides relatively modest benefits.

\begin{table}[t]
\centering
\caption{\textbf{Impact of exocentric views.}
Accuracy (\%) on 368 matched decisions.
Ego8 and Ego16 use 8 and 16 egocentric frames,
respectively, while Ego8+Exo8 combines 8 frames
from each viewpoint.}
\label{tab:egoexo}
\setlength{\tabcolsep}{3.5pt}
\renewcommand{\arraystretch}{1.1}
\resizebox{\columnwidth}{!}{
\begin{tabular}{lcccccc}
\toprule
& \multicolumn{3}{c}{Reasoning}
& \multicolumn{3}{c}{Visual Evidence} \\
\cmidrule(lr){2-4}
\cmidrule(l){5-7}
Model & Ego8 & Ego16 & +Exo8
      & Ego8 & Ego16 & +Exo8 \\
\midrule
Gemma4-31B-it
& 50.3 & 47.8 & \textbf{53.0}
& \textbf{60.1} & 58.4 & 58.4 \\
Qwen3.5-9B
& 39.7 & 42.1 & \textbf{43.5}
& 56.0 & \textbf{57.6} & \textbf{57.6} \\
InternVL3.5-8B
& 38.9 & 35.9 & \textbf{39.1}
& \textbf{45.1} & 41.6 & 43.2 \\
GPT-6-Luna
& \textbf{59.2} & 58.4 & \textbf{59.2}
& 62.0 & \textbf{62.2} & 61.4 \\
\bottomrule
\end{tabular}
}

\end{table}

\noindent\textbf{Exocentric Views.}
We further investigate whether additional exocentric
views improve agricultural decision understanding.
As shown in Table~\ref{tab:egoexo}, we compare
three settings: Ego8, Ego16, and Ego8+Exo8,
using 368 synchronized decision cases.
While adding exocentric frames does not consistently
improve performance over Ego8, Ego8+Exo8 achieves
higher Reasoning accuracy than Ego16 across all
four models, despite using the same total number
of frames.
In contrast, Visual Evidence accuracy shows
no consistent advantage from additional viewpoints.
These findings suggest that exocentric views may
provide complementary information for decision
reasoning that is not captured by simply increasing
the number of egocentric frames.

\subsection{Three-Step Diagnostic Analysis}
\begin{figure}[t]
    \centering
    \includegraphics[width=1.0\linewidth]{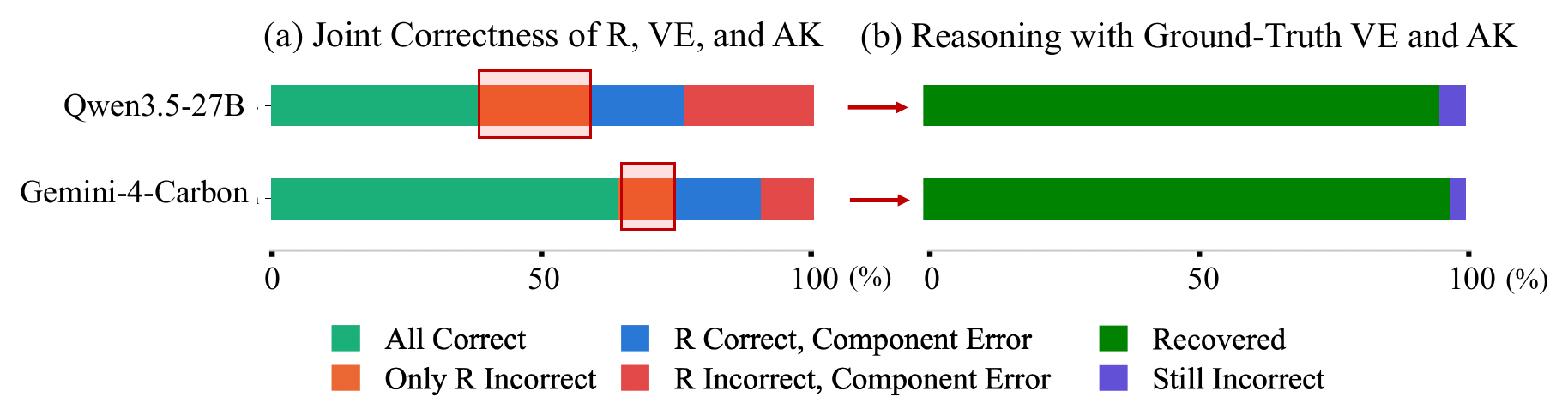}
\caption{\textbf{Diagnostic analysis of agricultural decision reasoning.}
(a) Joint correctness of R, VE, and AK.
(b) Reasoning performance when ground-truth VE and AK
answers are explicitly provided.}

    \label{fig:three_step_diagnostic}
\end{figure}

\noindent\textbf{Joint correctness across three tasks.}
To examine the relationship between visual evidence recognition, agricultural knowledge, and decision reasoning, we analyze the joint correctness of Reasoning (R), Visual Evidence (VE), and Agricultural Knowledge (AK) questions associated with each agricultural decision.
As shown in Fig.~\ref{fig:three_step_diagnostic}(a), correctly answering both VE and AK does not necessarily lead to a correct R answer.
Among cases where both VE and AK are answered correctly, Qwen3.5-27B fails on R in 35.0\% (140/400) of cases, while Gemini-4-Carbon fails in 13.9\% (70/503).
Conversely, among correctly answered R questions, 30.7\% (115/375) for Qwen3.5-27B and 20.0\% (108/541) for Gemini-4-Carbon have at least one incorrect component answer.
These results reveal discrepancies between component-level correctness and decision-level correctness, suggesting that successful reasoning cannot be reliably inferred from performance on either component alone.

\noindent\textbf{Oracle-assisted reasoning.}
We further investigate whether models can solve previously
failed R questions when the relevant visual evidence and
agricultural knowledge are explicitly provided.
We focus on cases where both VE and AK are correct but
R is incorrect, and provide the ground-truth VE and AK
answers as text, together with the original R question
and its answer choices, without video input.
This setting examines whether models can identify the
correct rationale from the given information alone.
As shown in Fig.~\ref{fig:three_step_diagnostic}(b),
Qwen3.5-27B and Gemini-4-Carbon resolve 95.0\% and
97.1\% of these reasoning failures, respectively.
These results suggest that most of these failures
can be resolved when the relevant visual evidence
and agricultural knowledge are explicitly presented.

\begin{figure*}[t]
    \centering
    \includegraphics[width=1.0\linewidth]{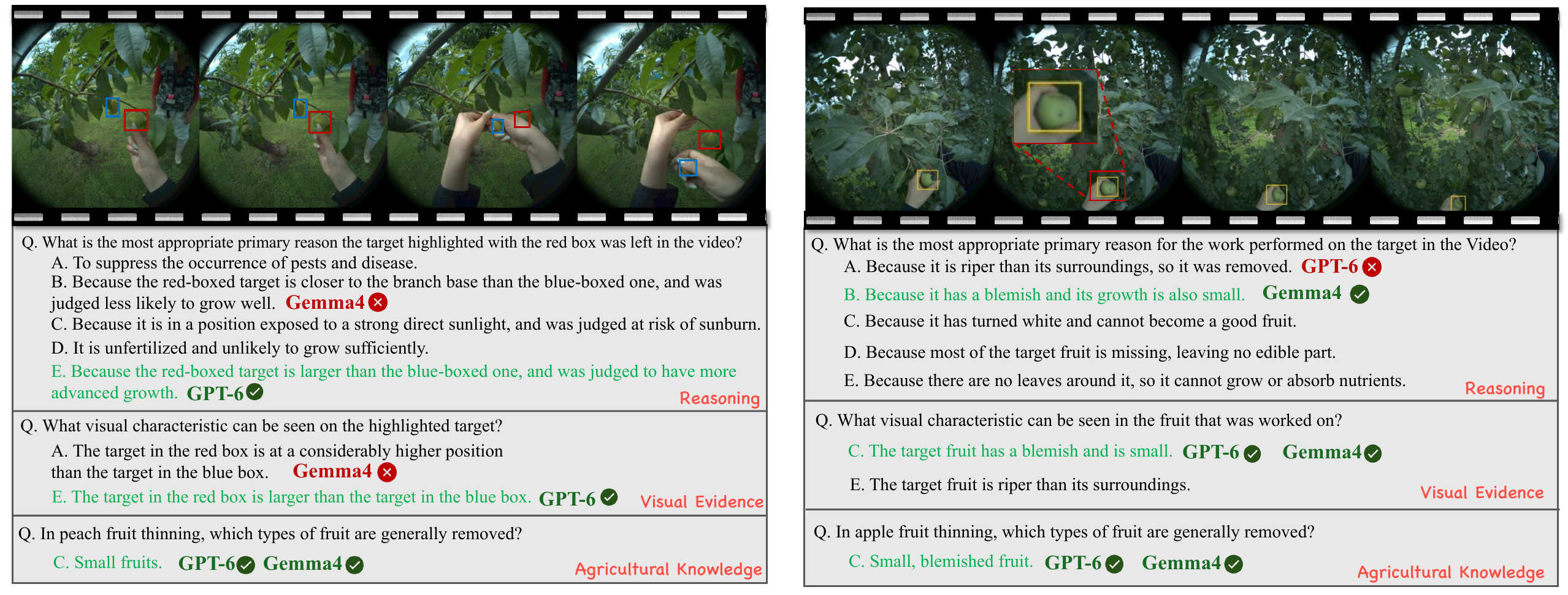}
\caption{\textbf{Qualitative examples.}
\textbf{(Left) Size.} Model predictions for a fruit thinning decision involving differences in fruit size. \textbf{(Right) Appearance / Damage.} Model predictions for a fruit thinning decision involving fruit damage and poor development.}
    \label{fig:qualitative1}
\end{figure*}

\noindent\textbf{Qualitative Examples.}
Figure~\ref {fig:qualitative1} compares the predictions of GPT-6-Luna and Gemma4-31B-it on two fruit thinning decisions.
In Fig.~\ref{fig:qualitative1} (left), both models answer the Agricultural Knowledge question correctly, but Gemma4-31B-it misidentifies the visual evidence and selects an incorrect reason, whereas GPT-6-Luna answers all three questions correctly. In Fig.~\ref{fig:qualitative1} (right), both models correctly answer the Visual Evidence and Agricultural Knowledge questions, yet GPT-6-Luna selects an incorrect reason while Gemma4-31B-it answers correctly. These examples illustrate that reasoning errors can stem from misperceived visual evidence, and that correct component answers do not always lead to the correct reason.

\subsection{Additional Analysis}
\noindent\textbf{Lexical Bias in Incorrect Predictions.}
We investigate whether VLMs exhibit preferences for
particular terms among incorrectly selected answers,
excluding all correct predictions.
Table~\ref{tab:lexical_bias} reports the difference
between the observed selection rate among incorrect
predictions and a random-choice baseline over the
four incorrect options for each question.
The results reveal distinct model-dependent patterns.
GPT-6-Luna shows a strong preference for ``upward,''
whereas Qwen3.5-27B tends to select ``smaller'' more
frequently than random choice.
Interestingly, several tendencies are shared across
models: ``unfertilized'' is consistently over-selected,
while ``disease'' is substantially under-selected.
These findings suggest that incorrect agricultural
reasoning is not uniformly distributed across answer
choices, but is associated with systematic lexical
preferences that vary across models and agricultural
concepts.

\noindent\textbf{Human Evaluation.}
Ten participants with academic backgrounds in agricultural science but little or no hands-on orchard experience answered 60 decision cases in total (20 per participant). They first answered the Reasoning (R) questions, then the Visual Evidence (VE) and Agricultural Knowledge (AK) questions, and finally revisited the R questions given the correct AK answers. Initial accuracy is 63.5\% on R, 78.0\% on VE, and 83.5\% on AK; given the AK answers, R accuracy rises from 63.5\% to 95.0\%. Thus, academic knowledge of agriculture alone is insufficient to infer the rationale behind field decisions, whereas the decision-specific knowledge makes it largely recoverable.

\begin{table}[t]
\centering
\caption{\textbf{Lexical preferences in incorrect predictions.}
Selection rate relative to random choice (pp).
Red/blue shading denotes over-/under-selection.}
\label{tab:lexical_bias}
\vspace{-3pt}
\small
\setlength{\tabcolsep}{4pt}
\renewcommand{\arraystretch}{0.90}
\begin{tabular}{lrrrr}
\toprule
Term & GPT-6 & Gemma4 & Gemini-4 & Qwen3.5-27B \\
\midrule
Upward       & \poscell{33.0} & \negcell{1.5}  & \negcell{2.0}  & \negcell{10.1} \\
Downward     & \poscell{24.7} & \poscell{20.6} & \poscell{24.3} & \poscell{6.9} \\
\addlinespace[1pt]
Larger       & \negcell{14.1} & \negcell{4.5}  & \negcell{10.3} & \negcell{5.2} \\
Smaller      & \poscell{7.8}  & \poscell{21.9} & \poscell{4.8}  & \poscell{31.6} \\
\addlinespace[1pt]
Unfertilized & \poscell{21.2} & \poscell{26.4} & \poscell{35.0} & \poscell{40.0} \\
Disease      & \negcell{23.6} & \negcell{14.8} & \negcell{20.0} & \negcell{22.7} \\
\bottomrule
\end{tabular}
\end{table}

\section{Conclusion}
We introduced GROW, a diagnostic egocentric VideoQA benchmark for understanding decision-making in real-world orchard operations. By evaluating Reasoning, Visual Evidence, and Agricultural Knowledge for each decision, GROW enables a fine-grained analysis of VLM capabilities. Our experiments reveal that even strong VLMs struggle to integrate visual observations and agricultural knowledge into decision reasoning. Further analyses highlight the importance of relevant visual evidence and surrounding context. We hope this benchmark will encourage further research on visually grounded agricultural decision understanding and intelligent assistance for real-world farming.

% \section*{LLM Usage Statement}
% We used LLMs (Claude and ChatGPT) for coding assistance and language editing. The research ideas, experimental design, and conclusions are our own. We reviewed all LLM-assisted content, verified the code and reported numbers against our experimental results, and take full responsibility for the manuscript.

\section{Acknowledgments}
This work was supported in part by JST CREST Grant Number JPMJCR26E1, JST ASPIRE Grant Number JPMJAP2303, and JST ACT-X Grant Number JPMJAX26LD, Japan. We thank Kengo Izumi and Kyoku Tei from the Institute for Sustainable Agro-ecosystem Services, The University of Tokyo, as well as all participating farms and growers, for their cooperation in data collection and for sharing their agricultural expertise.
{
    \small
    \bibliographystyle{ieeenat_fullname}
    \bibliography{main,refs_sec23}
}

\clearpage
\renewcommand{\thesection}{\Alph{section}}
\renewcommand{\thetable}{\Alph{table}}

\renewcommand{\thefigure}{\Alph{figure}}
\setcounter{section}{0}
\setcounter{figure}{0}
\setcounter{table}{0}
\setcounter{page}{1}

\newtcolorbox{promptbox}{
  colback=gray!8, colframe=gray!60, boxrule=0.5pt,
  arc=2pt, left=6pt, right=6pt}

% \makeatletter
% \def\@title{GROW: A Diagnostic Egocentric VideoQA Benchmark \\
% for Orchard Decision Reasoning}
% \makeatother

% \maketitlesupplementary

\twocolumn[
  \begin{center}
    {\Large\bfseries
    GROW: A Diagnostic Egocentric VideoQA Benchmark \\
    for Orchard Decision Reasoning\par}
    \vspace{10pt}
    {\large\bfseries Supplementary Material\par}
    \vspace{12pt}
  \end{center}
]

In this supplementary material, we provide additional
implementation details, dataset statistics, annotation
procedures, and qualitative examples.
% An accompanying video (grow\_trailer.mp4) provides
% a visual overview of GROW and its diverse agricultural
% operations.

\section{Implementation Details}
\label{sec:supp_implementation}

\subsection{Evaluation Prompts}

We use task-specific instruction prompts shared across all
evaluated models and agricultural operations.
The prompts are shown below.

\noindent\textbf{Reasoning and Visual Evidence.}
For R and VE questions, the following instruction
is used across all conditions with visual inputs:

\begin{promptbox}
\small\ttfamily
You are shown frames from a short video clip of an
agricultural operation. Answer the multiple-choice
question based on the provided video frames.
If colored boxes are present, yellow or red indicates
the target object, and blue indicates a reference object.
Respond with only the index (0-4) of the best answer.

\end{promptbox}

\noindent\textbf{Agricultural Knowledge.}
For AK questions, which do not require visual inputs,
we use:

\begin{promptbox}
\small\ttfamily
Answer the multiple-choice question using general
agricultural knowledge. This question is intentionally
scene-independent -- no image is provided because
none should be needed. Respond with the index (0-4)
of the single best answer.

\end{promptbox}

The question and five answer choices are provided as user
inputs. Their original ordering is preserved throughout
evaluation.

\noindent\textbf{Oracle-assisted reasoning.}
In the oracle setting, models receive the original
R question and its five answer choices, together
with the ground-truth VE and AK answers as text.
No video frames are provided.
This setting evaluates whether the correct rationale
can be identified when the relevant visual evidence
and agricultural knowledge are explicitly provided.

\subsection{Video Frame Sampling}

For each video clip, we uniformly sample up to
eight frames from the original video.
Sampling is performed at equally spaced frame
indices. When a clip contains fewer than eight
frames, all available frames are used without
duplication.

Frames are provided at their original resolution
without resizing and are encoded as JPEG images
with quality 92.

For questions requiring visual highlights,
we ensure that at least one sampled frame contains
a valid annotation of the target object.
If the uniformly sampled frames do not contain
the target annotation, the nearest sampled
position is replaced with a representative
keyframe selected based on target visibility
and size. The number of frames remains unchanged.

For visual annotations, a single target is
highlighted in \textcolor[HTML]{ffd400}{yellow}.
When a reference object is also present,
the target is highlighted in \textcolor[HTML]{e0453b}{red}
and the reference
in \textcolor[HTML]{3a6ff7}{blue}.
No text labels are rendered on the frames.
Questions that do not require visual highlights
are evaluated without these annotations
under the standard setting.

For each decision case, the R and VE questions
share the same sampled frames and visual annotations.

\subsection{Model Inference}

We evaluate each model using its corresponding inference
API or implementation. For OpenAI models, we use the
Responses API, while Gemini models are evaluated using
their respective generative APIs. Open-weight models are
evaluated using the Hugging Face Transformers library.

For API-based models, we use structured outputs to obtain
answer indices. For open-weight models, answer indices
are extracted from generated responses using a common
rule-based parsing procedure.
Responses from which no valid answer index can be
extracted are treated as incorrect predictions.

\subsection{Visual Input Ablations}

To investigate the effects of visual localization
and contextual information, we construct
four input conditions in addition to the
standard evaluation setting.

\noindent\textbf{Highlight.}
Target objects are explicitly highlighted
even for questions that are normally presented
without visual annotations.

\noindent\textbf{Cropped.}
Frames are cropped around the union of target
bounding boxes, with 50\% padding and a minimum
margin of 60 pixels.
The surrounding regions outside the crop
are removed.

\noindent\textbf{Masked.}
The target bounding-box region is obscured
with black pixels to remove its visual appearance.
The corresponding processing region is defined
using 100\% padding, with its extent limited
to 35\% of the frame dimensions.

\noindent\textbf{Text Only.}
All video frames are removed, while the original
question and answer choices are retained.
This setting evaluates R and VE questions
without access to visual evidence.

For highlight-dependent questions, the cropped
and masked variants retain the target annotation
to preserve the visual reference to the queried
object.

\subsection{Dataset Composition}

GROW contains 2,031 multiple-choice questions spanning
eight fruit crops and 30 crop--operation combinations
across 17 agricultural operations.
These questions are organized into 677 decision cases,
each comprising three questions targeting Reasoning (R),
Visual Evidence (VE), and Agricultural Knowledge (AK).
The eight crops include peach, grape, apple, kiwifruit,
mandarin, plum, persimmon, and pear.

\subsection{Agricultural Operations}

As shown in Table~\ref{tab:supp_operation_groups},
we organize the 17 agricultural operations into four
broader groups: Pruning, Thinning, Fruit Management,
and Shoot \& Canopy.

Pruning covers operations related to branch structure
and tree architecture.
Thinning includes operations associated with flower
and fruit selection.
Fruit Management encompasses a range of practices
related to fruit development, quality, and harvesting,
including grape-specific cluster management practices.
Shoot \& Canopy covers operations related to vegetative
growth, shoot positioning, and canopy structure.

\begin{table}[t]
\centering
\caption{\textbf{Agricultural operation groups.}
Mapping between individual agricultural operations
and the four operation groups used in our evaluation.}
\label{tab:supp_operation_groups}
\small
\setlength{\tabcolsep}{5pt}
\renewcommand{\arraystretch}{1.15}
\begin{tabular}{p{0.27\columnwidth}p{0.63\columnwidth}}
\toprule
Group & Agricultural Operations \\
\midrule
Pruning &
Pruning \\
\midrule
Thinning &
Fruit thinning, Flower thinning \\
\midrule
Fruit Management &
Harvesting, Berry thinning, Cluster shaping,
Cluster thinning, Gibberellin treatment,
Bagging, Ethylene treatment,
Astringency removal \\
\midrule
Shoot \& Canopy &
Shoot thinning, Leaf removal, Training,
Tendril removal, Bud removal, Shoot management \\
\bottomrule
\end{tabular}
\end{table}

\subsection{Video Collection and Decision Cases}

The videos were collected during agricultural
operations conducted between March and October 2026,
covering different stages of fruit cultivation
and management.
All recorded agricultural workers provided consent
for data collection and research use.

We extract short video clips centered on individual
agricultural decisions.
Each clip captures the visual context relevant
to a specific decision, such as selecting a fruit
for thinning, determining which branch to prune,
or identifying a shoot requiring management.

Across the 677 decision cases, the average clip
duration is 2.45 seconds, with a median of
2.03 seconds.
Most clips are short, with 92.3\% having durations
below five seconds.
The maximum clip duration is approximately
15 seconds.

\subsection{Egocentric and Exocentric Views}

In addition to egocentric recordings, we collect
exocentric videos that provide complementary
views of agricultural operations.
These recordings capture the surrounding scene
and the spatial relationships between workers,
plants, and manipulated objects.

Egocentric and exocentric recordings were temporally
aligned using audio cues, followed by manual
verification.
For each decision case with available synchronized
recordings, we select an exocentric view that
provides a complementary perspective of the
corresponding operation.
% The selected view may vary across decision cases
% within the same recording session, depending on
% object visibility and camera coverage.

In total, 368 decision cases have corresponding
exocentric views.
These paired recordings enable evaluation of
how camera viewpoint affects agricultural
decision understanding.

\section{Annotation Procedure and Quality Control}
\label{sec:supp_annotation}

\subsection{Expert-Guided Reasoning Annotation}

The annotation process was grounded in direct
observations of agricultural operations and
discussions with experienced workers during fieldwork.
The authors observed how workers selected and
manipulated individual plant organs and asked them
to explain the criteria underlying their decisions.
When the rationale was unclear, additional questions
were asked to clarify the relevant visual characteristics,
cultivation objectives, and expected outcomes.

The authors also performed agricultural operations
under expert guidance to better understand the
decision-making process. These firsthand observations
and discussions formed the basis of the reasoning
annotations, rather than relying solely on the
recorded videos.

After fieldwork, the authors reviewed the corresponding
video clips and identified the target objects associated
with individual decisions. Bounding-box annotations
were used to localize these targets over time.
Although some object annotations were initially
provided by a professional annotation company,
the authors reviewed the annotations and constructed
the reasoning descriptions based on the information
obtained during fieldwork.

Cases for which the decision rationale could not
be established with sufficient confidence, or for
which the relevant visual evidence was not observable,
were excluded from QA construction.

\subsection{Construction of the Three QA Tasks}

For each selected decision, we construct three
complementary QA tasks: Reasoning (R), Visual
Evidence (VE), and Agricultural Knowledge (AK).
The three questions are derived from the same
underlying decision but assess different aspects
of its interpretation.

\noindent\textbf{Reasoning QA.}
The R question asks why a particular operation
was performed on the target object.
The correct answer reflects the decision criteria
obtained from the agricultural worker and verified
against the observed operation.
The question assesses whether the model can interpret
the relevant visual observations in light of the
agricultural knowledge underlying the decision.

\noindent\textbf{Visual Evidence QA.}
The VE question focuses on observable characteristics
relevant to the decision, such as object size,
orientation, appearance, or spatial relationships.
The authors reviewed the corresponding video frames
to ensure that the correct answer was supported
by visible evidence rather than information
available only from expert explanations.

\noindent\textbf{Agricultural Knowledge QA.}
The AK question assesses the cultivation principles
underlying the decision without requiring observation
of the specific video. The authors formulated these
questions using knowledge obtained from agricultural
experts and verified that the correct answers reflected
generalizable agricultural practices rather than
conditions unique to the recorded scene.
When cultivation or training systems affect the correct
answer, the relevant system is explicitly specified
in the question.

\subsection{Answer Choice Design and Review}

Each question contains one correct answer and four
distractors. Correct answers were established from
human-annotated reasoning, visual evidence, and
agricultural knowledge descriptions.
Distractors were designed by the authors to represent
plausible but incorrect interpretations of each question,
with LLMs assisting in refining their wording and grammar.

The authors reviewed and revised all questions and
answer choices to ensure consistency with the underlying
annotations, plausibility of distractors, and uniqueness
of the correct answer, with particular attention to
agricultural terminology and context-dependent
cultivation practices.

\subsection{Human Evaluation}

\noindent\textbf{Evaluation protocol.}
Ten participants with academic backgrounds in agricultural science evaluated 60 decision cases, balanced across the four operation groups. Each participant answered 20 cases, with each case evaluated by three or four participants. For each case, participants watched the video and answered Reasoning (R), Visual Evidence (VE), and Agricultural Knowledge (AK) questions in this order, followed by R again after receiving the correct AK answer. One additional participant who discontinued after two cases was excluded.
All video clips were presented without audio.

\noindent\textbf{Results and error analysis.}
Human accuracy was 63.5\% for R, 78.0\% for VE, and 83.5\% for AK, increasing to 95.0\% for R after the correct agricultural knowledge was provided. To examine annotation quality, we identified 21 questions for which at least two participants selected the same incorrect option. The authors reviewed these questions against the corresponding videos and answer choices, identifying three questions requiring revision (1.7\% of the 180 questions), which have been corrected in the released dataset.

\noindent\textbf{Expert verification.}
An experienced grower independently assessed the validity
of eight R and three AK questions, including the annotated
correct answers and the distractors frequently selected by
human participants.
The expert confirmed the validity of the annotated answers
and the incorrectness of the examined distractors across
all 11 questions.
For three R questions requiring further clarification,
targeted follow-up questions confirmed the authors'
judgments.
The expert also provided feedback on wording and
cultivation-dependent conditions in the AK questions.

\section{Qualitative Examples}

\begin{figure*}[p]
    \centering
    \includegraphics[
        width=\textwidth,
        height=0.88\textheight,
        keepaspectratio
    ]{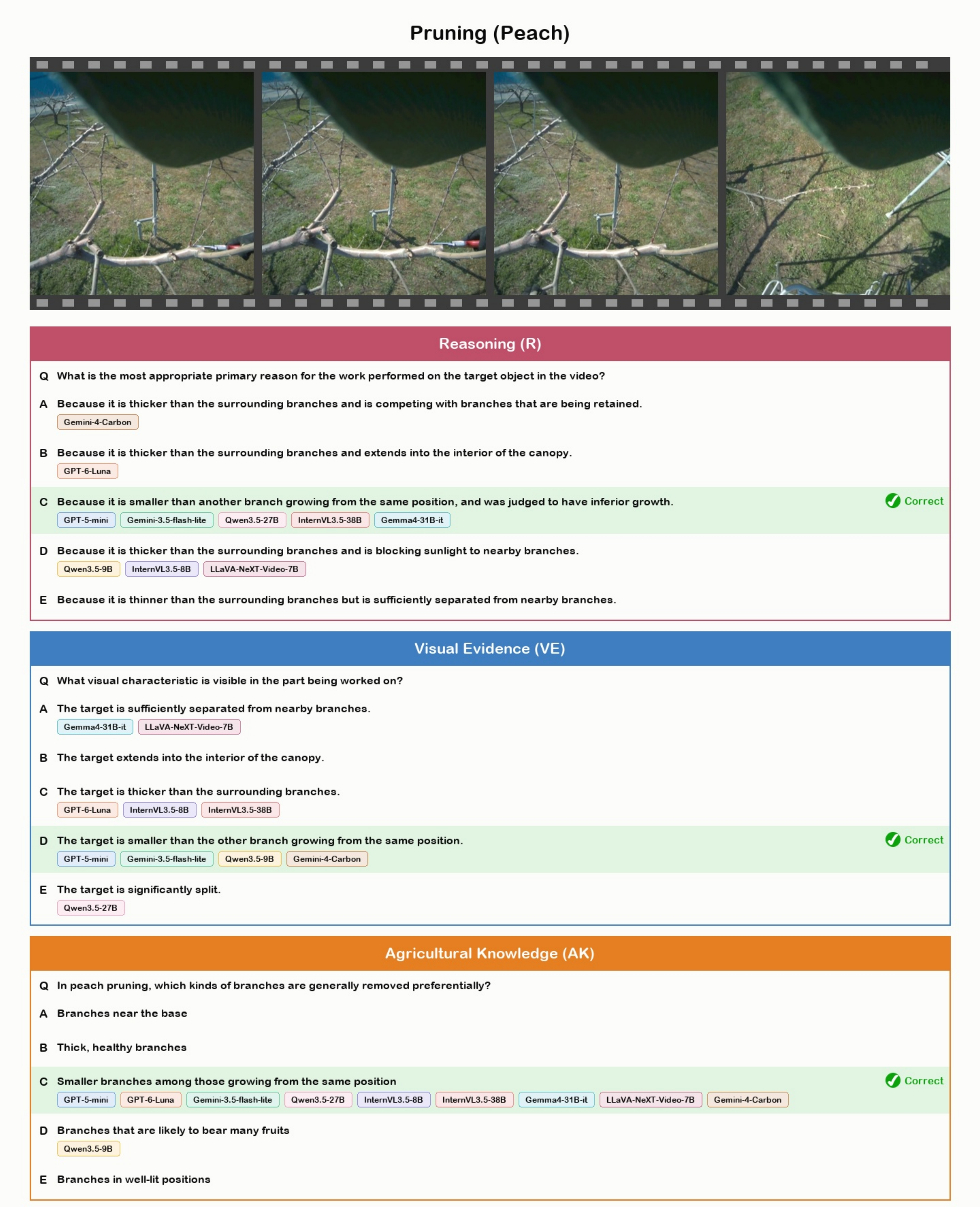}
    \caption{Qualitative example of peach pruning.}
    \label{fig:example_00_peach_pruning}
\end{figure*}

\begin{figure*}[p]
    \centering
    \includegraphics[
        width=\textwidth,
        height=0.88\textheight,
        keepaspectratio
    ]{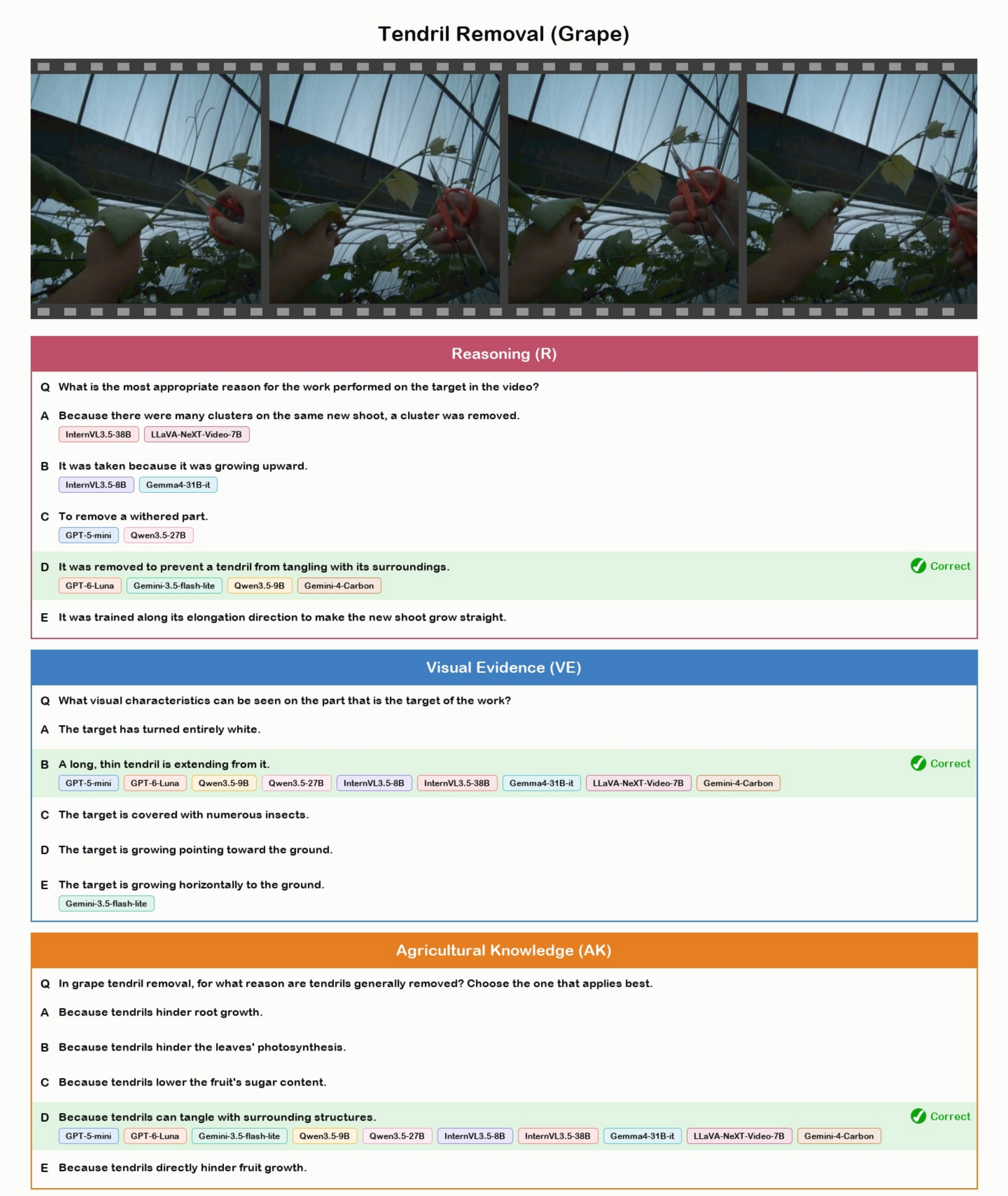}
    \caption{Qualitative example of grape tendril removal.}
    \label{fig:example_05_grape_tendril_removal}
\end{figure*}

\begin{figure*}[p]
    \centering
    \includegraphics[
        width=\textwidth,
        height=0.88\textheight,
        keepaspectratio
    ]{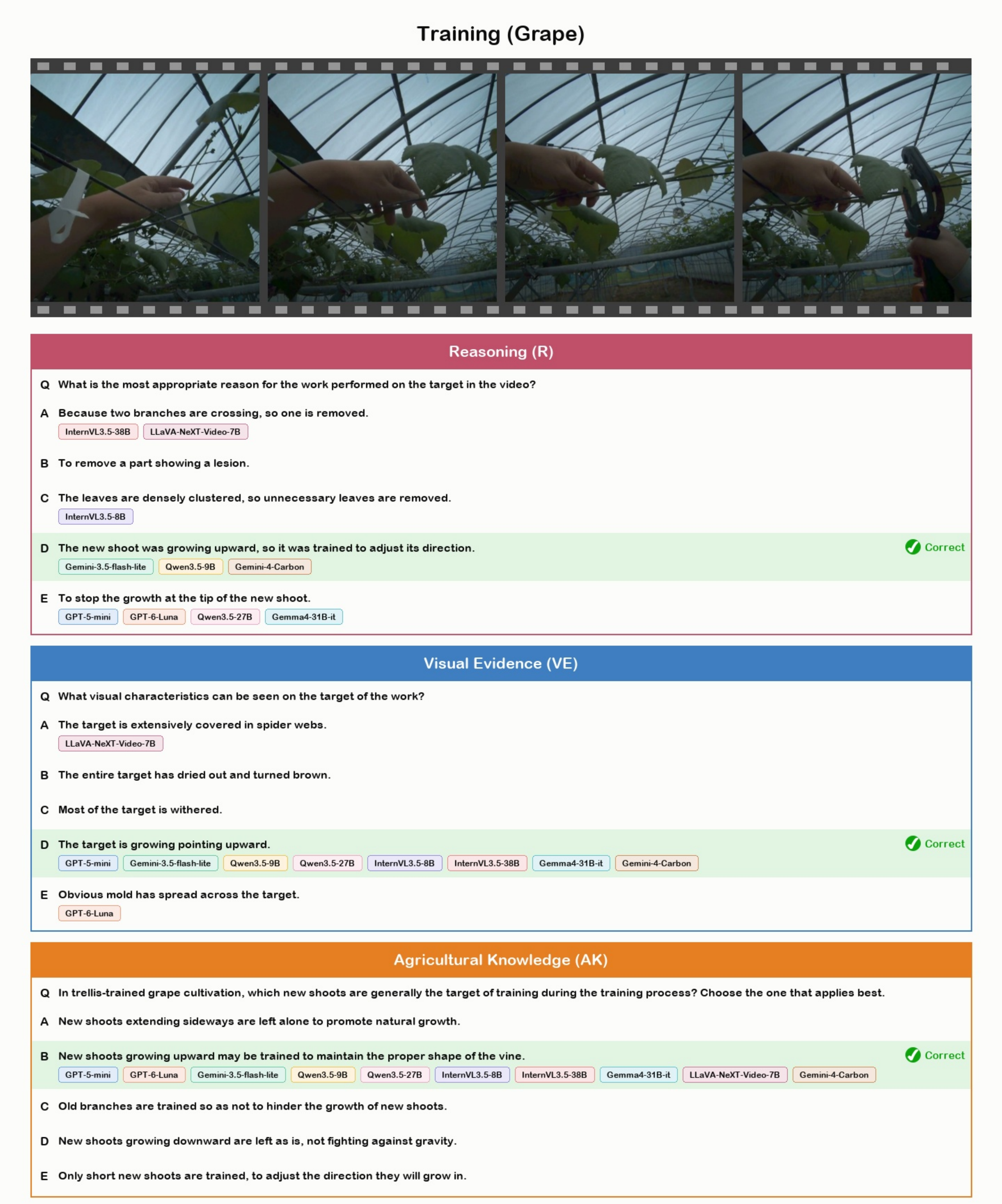}
    \caption{Qualitative example of grape training.}
    \label{fig:example_07_grape_training}
\end{figure*}

\begin{figure*}[p]
    \centering
    \includegraphics[
        width=\textwidth,
        height=0.88\textheight,
        keepaspectratio
    ]{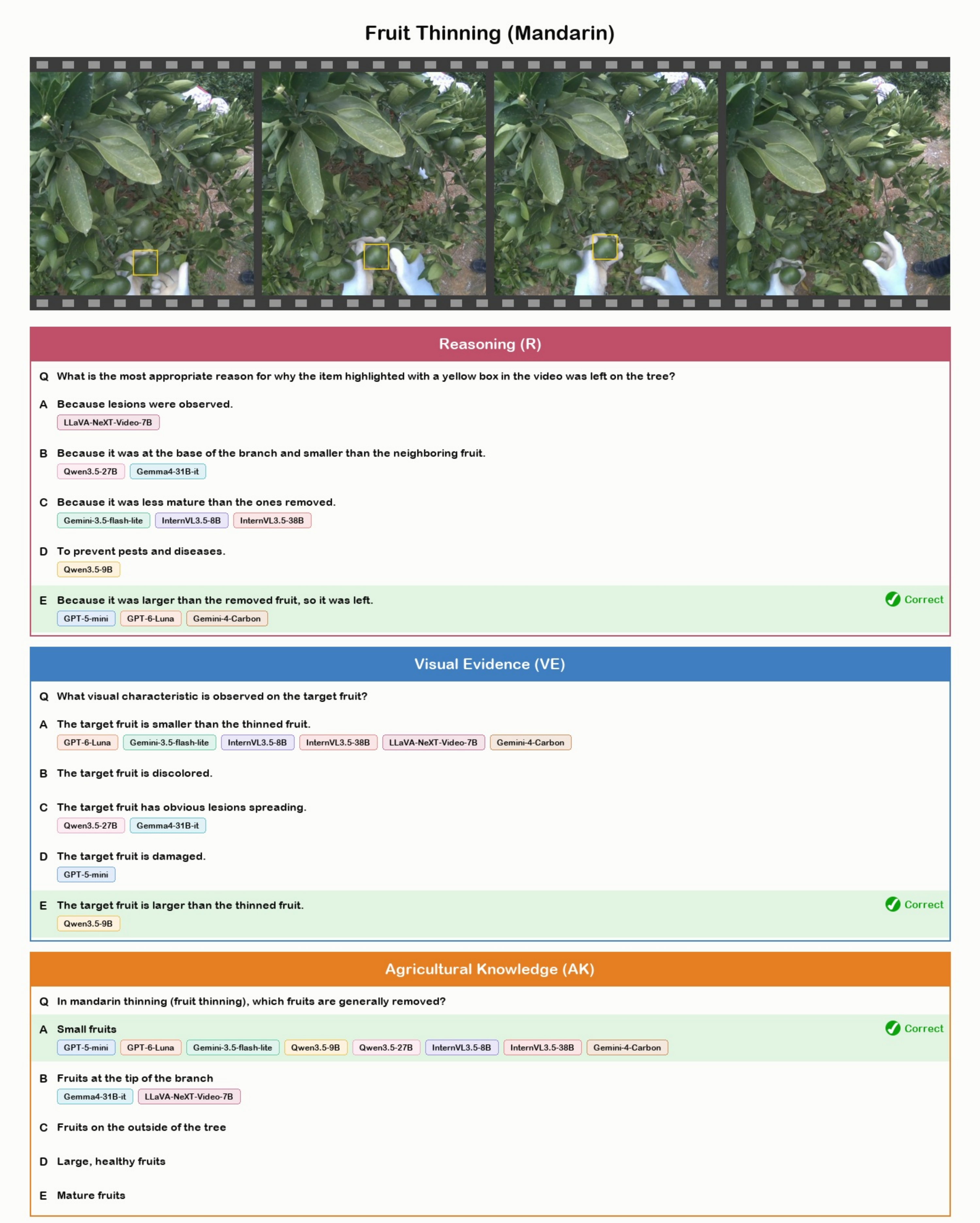}
    \caption{Qualitative example of mandarin fruit thinning.}
    \label{fig:example_42_mandarin_fruit_thinning}
\end{figure*}

\begin{figure*}[p]
    \centering
    \includegraphics[
        width=\textwidth,
        height=0.88\textheight,
        keepaspectratio
    ]{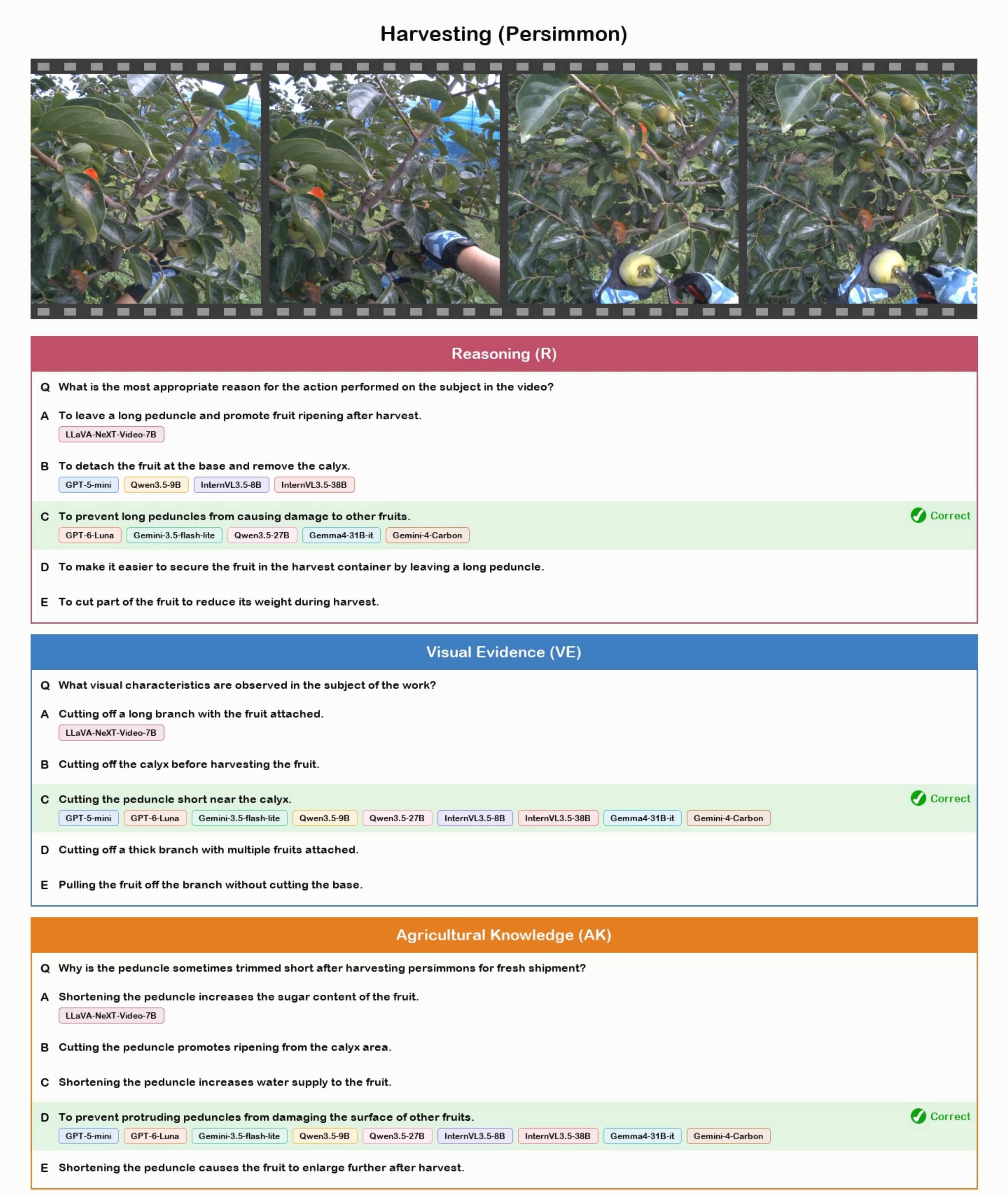}
    \caption{Qualitative example of persimmon harvesting.}
    \label{fig:example_26_persimmon_harvesting}
\end{figure*}

We present representative examples across diverse crops
and agricultural operations in
Figs.~\ref{fig:example_00_peach_pruning}--\ref{fig:example_26_persimmon_harvesting}.
Each example shows video frames, the corresponding
Reasoning (R), Visual Evidence (VE), and Agricultural
Knowledge (AK) questions, and model predictions.
Correct answers are highlighted in green.

\clearpage

\clearpage

\clearpage

\clearpage

\clearpage

\end{document}